\documentclass[letterpaper]{article} 
\usepackage{aaai2027}  
\usepackage[hyphens]{url}  
\usepackage{graphicx} 
\usepackage{natbib}  
\usepackage{caption} 
\usepackage{newfloat}
\usepackage{listings}
\DeclareCaptionStyle{ruled}{labelfont=normalfont,labelsep=colon,strut=off} 
\usepackage{booktabs}
\usepackage{amsmath,amssymb}
\usepackage{amsthm}
\usepackage{algorithm}
\usepackage{algorithmic}
\newcommand{\Ind}[1]{\mathbb{I}\{#1\}}
\DeclareMathOperator*{\argmax}{arg\,max}
\newcommand{\R}{\mathbb{R}}
\newcommand{\Prob}{\mathbb{P}}
\newcommand{\E}{\mathbb{E}}

\newtheorem{proposition}{Proposition}

\floatstyle{ruled}
\newfloat{listing}{tb}{lst}{}
\floatname{listing}{Listing}

\title{ReHedge: Replay-Enhanced Hedge for Active Learning Under Audited Annotation Budgets on Imbalanced Drifting Streams}
\author{
    Haopeng Duan, Hang Zhang, Jibing Wu\thanks{Corresponding author.}, Mao Wang, Yanmin Li, Lihua Liu, Hongbin Huang
}
\affiliations{

    National Key Laboratory for Big Data and Decision, National University of Defense Technology\\
    Changsha, Hunan 410073, China\\
    \{duanhp22, zhanghang13, wujibing, wangmao, yanminli, lihualiu, hbhuang\}@nudt.edu.cn
}

\begin{document}

\maketitle

\begin{abstract}
Online active learning on imbalanced and drifting streams needs to adapt from scarce supervision that it selects itself. Selectively acquired labels may not reflect the stream's class composition, and realized annotation counts can deviate from nominal budgets. The first distorts what the learner adapts to, and the second lets equal nominal budgets hide unequal label use. We present ReHedge, a replay-enhanced Hedge system that couples predictor adaptation, budget settlement, and label acquisition in one strict prequential loop. Specifically, its multi-depth Hedge learner aggregates classifiers attached at successive network depths and performs one bounded, class-balanced replay update per purchased label. Token-gated settlement charges initialization and keeps realized label use within one label of the target on every sample path. A complementary acquisition rule tracks cumulative class composition with candidate-level inverse propensity weights and raises its exploration floor as estimated imbalance grows. Evaluated on 14 streams against six baselines at four budgets, ReHedge attains the highest mean Macro-F1 and AUC at the two main budgets, with margins of at least 2.7 and 4.2 percentage points over the strongest baseline for each metric. Ablations indicate that most of these gains stem from multi-depth aggregation and balanced replay, with smaller acquisition effects concentrated on ranking quality and class-composition tracking. Cost audits reveal substantial deviations from nominal budgets in several baselines, while matched-cost reruns retain ReHedge's advantage, supporting joint reporting of performance and realized annotation cost.
\end{abstract}

\begin{links}
    \link{Code}{https://github.com/Duhope/ReHedge}
\end{links}

\section{Introduction}

Deployed classifiers in spam filtering, credit scoring, and environmental monitoring process examples continuously, yet acquiring true labels may require expert annotation, laboratory measurement, or delayed verification \citep{zhao2013cost,joulani2013online,fahy2023classification}. An online active learner must therefore predict before observing the current label, decide whether to purchase it, and adapt in a single pass using only labels retained so far \citep{zliobaite2014active,cacciarelli2024active}. This task becomes particularly difficult when the distribution drifts and the operationally important class is rare. Drift makes historical evidence stale, whereas imbalance can preserve high overall accuracy despite deteriorating minority-class recognition \citep{lu2019learning}. Under a tight annotation budget, acquisition and adaptation are coupled. The queried subset determines both the supervision used for model updates and the class composition observed by the learner \citep{zhang2018onlineadaptive}, while the nominal budget may differ from the supervision actually realized.

Streaming active learning addresses nonstationarity through randomized
uncertainty, adaptive budget allocation, and ensembles of stable and dynamic
classifiers \citep{shan2019online,aguiar2024dynamic}. Imbalanced online
learning instead emphasizes cost-sensitive objectives, asymmetric queries,
and rare class updates \citep{yan2017framework}. Integrated systems further
couple acquisition with paired or oversampling ensembles
\citep{zhang2018paired,aguiar2023active}. However, an end-to-end system must
handle three dependencies simultaneously. First, class statistics estimated
from selectively acquired labels may characterize the queried sample rather
than the stream population
\citep{huang2006correcting,zhang2022reinforcement,farquhar2021statistical}.
Second, equal nominal budgets may yield unequal realized label counts when
initialization is uncharged or native query policies consume fewer or more
labels than their assigned targets. Third, purchased labels remain sparse
and class skewed, so adaptation must use each purchase without allowing
majority examples to dominate. These dependencies call for acquisition, budget settlement, and model updating to be specified within one strict online protocol.

We propose ReHedge, a replay-enhanced Hedge system for budgeted learning on
imbalanced and nonstationary streams under sparse, selectively observed
feedback. Its adaptation module combines predictions from multiple network
depths through online Hedge weighting \citep{freund1997decision}, and each
purchased label then triggers a bounded, class-balanced replay update, so
that scarce supervision is exploited without letting majority examples
dominate. Token-gated settlement separates stochastic candidate generation
from purchase authorization, charges the initialization prefix, and keeps
terminal spending within one label of the target on every sample path. A
complementary acquisition module uses inverse propensity weights to update
cumulative class composition at candidate purchases
\citep{horvitz1952generalization}. The tracked composition then
parameterizes a class-balanced risk utility and a prior-safe exploration
floor, reducing reliance on potentially miscalibrated model scores as
estimated imbalance increases \citep{li2025robust}. ReHedge thereby
integrates predictor adaptation, budget settlement, and candidate selection
within one strict prequential loop. Our main contributions are:
\begin{itemize}
\item We develop ReHedge as an acquisition--adaptation system for
budgeted learning on imbalanced drifting streams. Its learner combines
multi-depth Hedge aggregation with one bounded, class-balanced replay
update per purchase. A complementary propensity-weighted acquisition
rule tracks cumulative class composition for class-balanced querying,
with updates at candidate purchases satisfying conditional
unbiasedness (Proposition~\ref{prop:ipw}).
\item We formalize a strict prequential protocol with audited
annotation budgets. Prediction precedes querying, initialization is
charged, and token-gated settlement keeps terminal label use within
one label of the target on every sample path
(Proposition~\ref{prop:budget}), without thresholds tuned on
validation data or a drift detector.
\item We evaluate ReHedge against six systems on 14 streams and four
annotation budgets. ReHedge achieves the highest mean Macro-F1 and
AUC at both main budgets, with Holm-significant AUC gains over all
baselines and Macro-F1 gains over nearly all baselines. Ablations show
that most of ReHedge's margin over a single-head online reference stems
from its multi-depth learner, with smaller, complementary acquisition
gains in ranking quality and composition tracking. Cost audits reveal
substantial deviations from nominal budgets in several baselines, and
matched-cost comparisons retain ReHedge's advantage.
\end{itemize}

\section{Related Work}

\paragraph{Active learning on drifting streams.}
Online active learning predicts each arriving instance but purchases only
selected labels, so acquisition must remain informative as both the data
distribution and decision boundary evolve
\citep{gama2014survey,cacciarelli2024active}. Randomized variable uncertainty
addresses this challenge through stochastic querying when fixed uncertainty
thresholds become unreliable under drift \citep{zliobaite2014active}.
Later systems distribute drift response between acquisition and model
updating. OALE combines a stable classifier with dynamic classifiers refreshed
from acquired labels \citep{shan2019online}; CogDQS incorporates local density
into a dual query mechanism to distinguish drift from noise
\citep{liu2023cogdqs}; and DBAL temporarily increases the acquisition rate
after detected drift \citep{aguiar2024dynamic}. Although these methods adapt
annotation use to nonstationarity, their initialization and native budget
rules can translate equal nominal budgets into unequal realized supervision.
ReHedge therefore treats budget realization as part of the online protocol.
It charges initialization and uses token settlement to separate candidate
generation from purchase authorization, keeping realized label use within
one label of the target without a drift detector or a query threshold tuned
on validation labels.

\paragraph{Imbalanced streams under annotation constraints.}
Class imbalance and drift can degrade minority recognition despite high
overall accuracy \citep{wang2018systematic}. Fully supervised methods
rebalance online updates through resampling or instance weighting but do
not address selective annotation \citep{wang2015resampling,
farooq2025minorare}. With limited labels, paired ensembles
and CALMID coordinate querying and adaptation through stable and dynamic
models or asymmetric margins \citep{zhang2018paired,liu2021comprehensive};
ROALE-DI learns acquisition through reinforcement learning
\citep{zhang2022reinforcement}, while BOS combines budgeted querying with
online oversampling \citep{aguiar2023active}. DSAAI combines submodular
selection with activation intervals \citep{liu2024dynamic}, MTSGABL uses
memory for drift adaptation in submodular querying \citep{liu2023mtsgabl},
and DMI-DD and DCAL rank chunk queries using interpretation or imbalance
signals \citep{he2024dmi,lin2026dynamic}. Clustering designs connect
acquisition to ensembles, pseudolabels, or budgeted local drift detection
\citep{halder2023autonomic,guo2024semi,guo2024robust}. ActiSiamese and
SiameseDuo++ combine selective acquisition with augmentation in latent
representations \citep{malialis2022nonstationary,malialis2025siameseduo}.
Yet acquired labels may not preserve stream class prevalence
\citep{beygelzimer2009importance,farquhar2021statistical,chen2025balanced}.
ReHedge addresses this dependence through inverse propensity weighting for
stochastic candidate purchases and, unlike ensemble or oversampling
learners, adapts through a depthwise Hedge predictor using bounded SMOTE
replay balanced by class after each purchase \citep{chawla2002smote}.

\paragraph{Online aggregation across model depths.}
Online aggregation adapts model capacity by weighting predictors of varying
complexity. Under bounded losses, Hedge attains sublinear regret against the
best fixed expert, while Fixed-Share redistributes weights to track changing
comparators \citep{freund1997decision,herbster1998tracking}. Online deep
learning applies this principle to classifiers at different network depths
\citep{sahoo2018online}, whereas autonomous learners modify their architecture
after drift \citep{ashfahani2019autonomous}. These methods, along with
imbalanced replay mechanisms such as reservoir sampling with class balancing
\citep{chrysakis2020online}, generally assume every arriving label is
available. ReHedge extends depthwise aggregation to selective supervision
with sparse feedback and skewed classes: Hedge weights are updated only after
a purchase, each head is evaluated before the model update, and each acquired
label triggers bounded replay balanced by class. A positive smoothing floor
allows each depth to regain influence after drift. With token settlement and
propensity weighting for acquisition, these components form an ordered system
that accounts for selective supervision while controlling realized
annotation cost.

\section{Problem Setup and Budget Protocol}

\paragraph{Setting.}
We study binary online active learning on imbalanced, drifting streams. At each time $t$, $(x_t,y_t)\sim P_t$, where $x_t\in\R^d$ and $y_t\in\{0,1\}$. The instantaneous class prior is $\pi_{t,c}=\Prob_t(y_t=c)$, and its cumulative average is $\bar{\pi}_{t,c}=t^{-1}\sum_{s=1}^{t}\pi_{s,c}$. Under class prior drift, this cumulative composition, rather than the instantaneous prior, is ReHedge's  tracking target for acquisition, which it approximates online from purchased labels only.

Let $Q_t\in\{0,1\}$ indicate acquisition of $y_t$ and $N_t=\sum_{s=1}^{t}Q_s$ the cumulative label count. For stream length $T$ and nominal budget $B\in(0,1)$, the target is $K=\lfloor BT\rfloor$ labels. Appendix Table~1 summarizes the notation.

\paragraph{Strict protocol.}
To prevent post-update evaluation leakage and unequal cost accounting, we impose three
requirements.

\begin{enumerate}
\item[(R1)] \textbf{Prediction precedes querying.}
The predictive score and $\hat y_t$ are recorded before deciding $Q_t$.
Query decisions may use only $x_t$, the available interaction history,
and internal randomness. A purchased label $y_t$ is revealed afterward
and affects predictions only from time $t+1$.

\item[(R2)] \textbf{Initialization is charged.}
Every warm-start item is predicted before reveal and charged to $K$. ReHedge and methods requiring a warm start use $n_0=\min\{n_{\mathrm{init}},K\}$; methods whose native protocol has no warm start use $n_0=0$ and are audited on the same terms.

\item[(R3)] \textbf{Realized cost is audited.}
After initialization, ReHedge uses
\begin{equation}
b=\frac{K-n_0}{T-n_0}.
\label{eq:activebudget}
\end{equation}
Token settlement guarantees $0\leq K-N_T\leq1$ on every sample path
(Proposition~\ref{prop:budget}). Baselines retain their native budget
mechanisms, and their realized costs are reported.
\end{enumerate}

Requirements R1--R3 govern all methods; the sample-path guarantee is
specific to ReHedge. Appendix~A gives the information constraints and
boundary cases.

\section{Method}

\subsection{Overview}

\begin{figure*}[t]
    \centering
    \includegraphics[width=\textwidth]{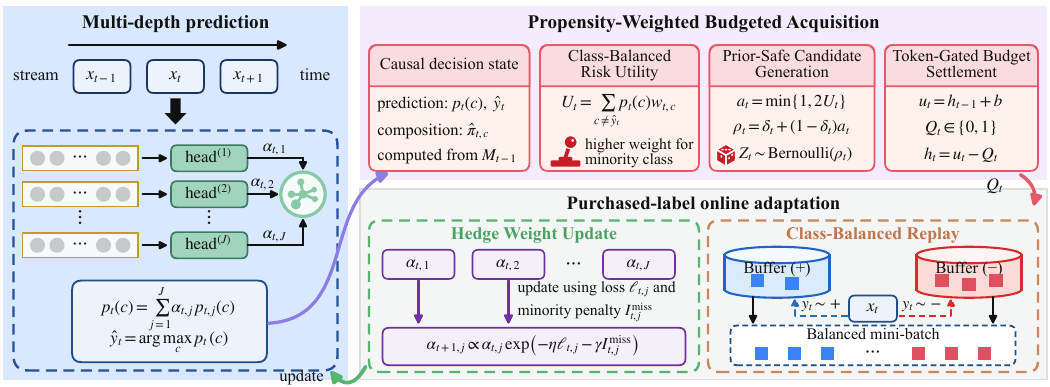}
    \caption{\textbf{Overview of ReHedge.}
    Predictions from multiple network depths are aggregated before querying.
    Using the pre-query state, acquisition evaluates class-balanced risk,
    generates a prior-safe candidate, and authorizes its purchase through
    token settlement. Candidate purchases update class tracking with propensity weights; every purchase activates the 
    Hedge update and class-balanced replay.}
    \label{fig:rehedge_overview}
\end{figure*}

ReHedge realizes the strict protocol through the ordered online loop in
Figure~\ref{fig:rehedge_overview}. Let $\mathcal F_{t-1}$ contain the model
parameters, replay buffers, cumulative class masses, and token state
available before $x_t$ arrives. Given $x_t$, the learner first records
$p_t(c)=p(c\mid x_t,\mathcal F_{t-1})$ and
$\hat y_t=\argmax_c p_t(c)$. Using only this pre-query state, the acquisition
module samples a candidate indicator $Z_t$ and combines it with the token
balance to determine the realized purchase $Q_t$. The current label is
revealed and used for adaptation only if $Q_t=1$. Therefore, information
revealed at time $t$ can affect predictions and candidate probabilities only
from item $t+1$ onward.

The acquisition module applies candidate-level propensity weighting to
cumulative class tracking, raises its exploration floor as the estimated
class imbalance increases, and settles purchases against the token budget.
This keeps terminal label use within one label of the target. Each purchase
then triggers one bounded, class-balanced replay update in the adaptation
module. ReHedge requires neither a query threshold tuned on validation data
nor an explicit drift detector. Appendix Algorithm~1 provides the complete
procedure.

\subsection{Propensity-Weighted Budgeted Acquisition}

\subsubsection{Propensity-Weighted Class Tracking}

We initialize cumulative class masses as $M_{0,c}=1$ and compute
$\hat\pi_t$ from $M_{t-1}$ before deciding whether to query item $t$.
Let $S_t=1$ denote a purchase triggered by the Bernoulli candidate when a
full token is available, and let $F_t=1$ denote a charged initialization
or forced catch-up purchase. These events are disjoint and satisfy
$Q_t=S_t+F_t$:
\begin{equation}
\begin{aligned}
\hat\pi_{t,c}
&= \frac{M_{t-1,c}}{\sum_k M_{t-1,k}}, \\
M_{t,c}
&= M_{t-1,c}+
\begin{cases}
\dfrac{1}{\max\{\rho_t,\epsilon\}}\Ind{y_t=c}, & S_t=1,\\[3pt]
\Ind{y_t=c}, & F_t=1,\\
0, & Q_t=0.
\end{cases}
\end{aligned}
\label{eq:ipw}
\end{equation}
Here, $\epsilon=10^{-12}$ provides numerical stability throughout the online procedure. Thus, inverse-propensity weighting applies only to stochastic candidate purchases. Initialization and forced catch-up purchases receive unit weight, and an unqueried item leaves the masses unchanged.

At an eligible active decision, the weighted candidate contribution equals
the corresponding fully observed class indicator in conditional expectation.

\begin{proposition}[Candidate-level conditional identity]
\label{prop:ipw}
Suppose a full token is available at step $t$, so that $S_t=Z_t$ with
$Z_t\sim\mathrm{Bernoulli}(\rho_t)$
(Eqs.~\eqref{eq:priorsafe} and~\eqref{eq:tokens}). If
$\rho_t\geq\epsilon$, then, for each class $c$,
\begin{equation*}
\E\!\left[
  \frac{S_t}{\max\{\rho_t,\epsilon\}}
  \Ind{y_t=c}
  \,\middle|\,
  x_t,y_t,\mathcal F_{t-1}
\right]
=\Ind{y_t=c}.
\end{equation*}
\end{proposition}

Appendix~B.1 gives the proof and boundary cases. This local identity applies only to eligible candidate purchases; it does not establish
unbiasedness of the full mass update or cumulative estimate $\hat\pi_t$
under forced settlement, pseudocount initialization, adaptive feedback, or
prior drift.

\subsubsection{Class-Balanced Risk Utility}

Prediction uncertainty values both error directions symmetrically even when
one class is rarely observed. ReHedge instead weights each alternative to
the current prediction by its estimated rarity:
\begin{equation}
U_t
= \sum_{c\ne\hat y_t}p_t(c)w_{t,c}, \qquad
w_{t,c}
= \frac{\min_k\hat\pi_{t,k}}{\hat\pi_{t,c}}.
\label{eq:utility}
\end{equation}
The estimated rarer class receives weight one. A rare alternative to a
majority prediction therefore retains its full value, whereas a common
alternative to a minority prediction is discounted. Under estimated
balance, $U_t=1-p_t(\hat y_t)$.

\subsubsection{Prior-Safe Candidate Generation}

For binary predictions, $U_t\in[0,1/2]$. ReHedge maps this range to $[0,1]$
and combines it with the estimated cumulative class gap:
\begin{equation}
\begin{aligned}
a_t
&=\min\{1,2U_t\}, \qquad
\delta_t=\lvert\hat\pi_{t,0}-\hat\pi_{t,1}\rvert,\\
\rho_t
&=\delta_t+(1-\delta_t)a_t, \qquad
Z_t\sim\mathrm{Bernoulli}(\rho_t).
\end{aligned}
\label{eq:priorsafe}
\end{equation}
The factor two follows from the binary range and is fixed across streams.
When $\delta_t$ is small, candidate generation is governed mainly by
class-balanced risk. As $\delta_t$ grows, the floor
$\rho_t\geq\delta_t$ reduces dependence on the model ranking. In the limit
$\delta_t\to1$, candidate generation becomes independent of item content,
leaving token settlement to determine queried positions. This is a
conservative fallback, not a claim that the candidate rule is superior in
isolation.

\subsubsection{Token-Gated Budget Settlement}

Let $h_{t-1}$ be the unspent balance before active step $t$ and
$u_t=h_{t-1}+b$, with $b$ defined in Eq.~\eqref{eq:activebudget}. For
$t>n_0$,
\begin{equation}
\begin{aligned}
S_t
&=\Ind{u_t\ge1}Z_t, \qquad
F_t=\Ind{u_t\ge2}(1-Z_t),\\
Q_t
&=S_t+F_t, \qquad
h_t=u_t-Q_t.
\end{aligned}
\label{eq:tokens}
\end{equation}
A candidate is purchased only with a full token. If the balance reaches two
tokens and the candidate abstains, ReHedge purchases the current item to
prevent persistent underspending. The events remain disjoint, determining
the applicable branch of the mass update in Eq.~\eqref{eq:ipw}.

\begin{proposition}[One-label-tight budget settlement]
\label{prop:budget}
Assume $0\leq n_0\leq K<T$, set $N_{n_0}=n_0$ and $h_{n_0}=0$, and apply
Eq.~\eqref{eq:tokens} for $t=n_0+1,\ldots,T$. For every realization of
$\{Z_t\}$,
\[
0\leq h_t<2,
\qquad
0\leq K-N_T=h_T\leq1.
\]
Consequently, $N_T\in\{K-1,K\}$.
\end{proposition}

Appendix~B.2 gives the proof. ReHedge never exceeds the target and leaves
at most one label unused. The guarantee concerns annotation count, not the
utility of purchased labels.

\subsection{Imbalance-Aware Online Adaptation}

Each purchased label triggers one model update on at most $2m$ replay items without consuming additional labels. Because adaptation follows the recorded decision $Q_t$, it cannot change the current purchase or token balance. The updated model affects only later predictions and candidate probabilities in the evolving data stream.

\subsubsection{Multi-Depth Hedge Prediction}

The backbone follows hedged online deep learning
\citep{sahoo2018online}: an MLP with $H$ hidden layers carries one linear
head at each depth from $d_0$ onward, yielding $J=H-d_0+1$ predictors with
different effective capacities. ReHedge aggregates their outputs through
Hedge weighting \citep{freund1997decision}:
\begin{equation}
p_t(c)
=\sum_{j=1}^{J}\alpha_{t,j}
  \mathrm{softmax}\!\left(z_t^{(j)}\right)(c),
\label{eq:fusion}
\end{equation}
where $\alpha_{t,j}\ge0$ and $\sum_j\alpha_{t,j}=1$. These heads share a backbone and are updated online; Hedge is therefore used as an adaptive aggregation rule, without invoking the classical regret guarantee for fixed experts. Relative to Hedge Backpropagation, ReHedge updates only after purchases and trains on class-balanced replay.

\subsubsection{Class-Balanced Replay}

Selective acquisition can leave purchased labels severely imbalanced, so an
anchor-only update may reinforce the observed skew. Each class maintains a
FIFO buffer of its $w$ most recent purchased items. After adding an anchor
$(x_t,y_t)$, ReHedge excludes it from the same-class neighbor pool and forms
synthetic items only between purchased same-class endpoints in model-input
space:
\begin{equation*}
\widetilde x=x_i+\lambda(x_j-x_i),
\qquad \lambda\sim\mathrm{Uniform}(0,1),
\end{equation*}
following SMOTE interpolation \citep{chawla2002smote}. For an anchor of
class $c$, the batch contains the anchor and up to $m-1$ same-class
interpolants, together with up to $m$ real or interpolated items from class
$1-c$. When both classes are available, the larger side is truncated while
retaining the anchor, producing equal class counts. If no opposite-class item
is available, only the anchor is used. Hence
$|\mathcal R_t|\leq2m$, and no unqueried label enters replay.

Let $r_t=|\mathcal R_t|$, and let $p_{t,j}(\cdot\mid x)$ denote head $j$'s
pre-update output. The network receives one AdamW step on the head-weighted
cross-entropy
\begin{equation}
\mathcal L_t
=-\frac{1}{r_t}\sum_{(x,y)\in\mathcal R_t}
  \sum_{j=1}^{J}\alpha_{t,j}\log p_{t,j}(y\mid x).
\label{eq:replayloss}
\end{equation}

\subsubsection{Hedge Weight Update}

Before the AdamW step, head $j$ incurs the bounded confidence loss
\begin{equation*}
\ell_{t,j}
=
1-\frac{1}{r_t}
\sum_{(x,y)\in\mathcal R_t} p_{t,j}(y\mid x).
\end{equation*}
For the Hedge penalty, using only purchased labels, define
\begin{equation*}
\begin{aligned}
C_{t-1,c}
&=\sum_{s=1}^{t-1}Q_s\Ind{y_s=c}, \quad
\hat y_{t,j}
=\arg\max_c p_{t,j}(c\mid x_t),\\
I_{t,j}^{\mathrm{miss}}
&=
\Ind{C_{t-1,y_t}<C_{t-1,1-y_t}}
\Ind{\hat y_{t,j}\neq y_t}.
\end{aligned}
\end{equation*}
The first indicator is zero when the purchased class counts are tied.
Because these counts arise from selective acquisition, the
training-time minority may differ from the fixed evaluation minority
used in the reported metrics.

Using these pre-update quantities, ReHedge updates
\begin{equation}
\begin{aligned}
\alpha'_{t+1,j}
&=\alpha_{t,j}
  \exp\!\left(-\eta\ell_{t,j}
  -\gamma I_{t,j}^{\mathrm{miss}}\right),\\
\alpha_{t+1,j}
&=\frac{\max\{\alpha'_{t+1,j},s/J\}}
        {\sum_k\max\{\alpha'_{t+1,k},s/J\}} .
\end{aligned}
\label{eq:hedge}
\end{equation}
Here $\eta=-\log\beta$ with $0<\beta\le1$, $\gamma\ge0$, and $0<s<1$.
The pre-normalization floor $s/J$ preserves positive support for every head
but is not a strict lower bound after normalization. It allows previously
downweighted depths to regain influence after drift. The term $\gamma I_{t,j}^{\mathrm{miss}}$ is a secondary safeguard:
setting $\gamma=0$ shifts Macro-F1 and AUC only marginally. We retain it as a cost-free bias toward minority recall under severe empirical imbalance.

\section{Experiments}
\subsection{Experimental Setup}
\paragraph{Streams and budgets.}
We evaluate 14 temporally ordered binary streams: six controlled synthetic
streams from the Agrawal, Sine, and RandomTree generators
\citep{agrawal1993database,gama2004learning,domingos2000mining,
montiel2021river}, and eight real streams from repositories, UCI
datasets, and credit-risk competitions
\citep{souza2020challenges,zhang2008ozone,mohammad2012phishing,
kaggle2011gmsc,pakdd2009competition,harries1999splice}. Appendix Table~2
summarizes sources, statistics, and preprocessing. Budgets are 3\%, 5\%,
10\%, and 20\%; the main text reports 10\% and 20\%, with lower budgets
in Appendix~E. Stochastic methods share five seeds and synthetic
realizations. 
\paragraph{Baselines and protocol.}
We compare ReHedge with OALE \citep{shan2019online}, CogDQS
\citep{liu2023cogdqs}, BOS \citep{aguiar2023active}, MTSGABL
\citep{liu2023mtsgabl}, DBAL \citep{aguiar2024dynamic}, and DSAAI
\citep{liu2024dynamic}. For each item, the score and prediction are
recorded before querying; a purchased label is revealed afterward and
before any update. Native initialization follows the same order, with
predictions evaluated and labels charged. We audit realized cost while
retaining each baseline's native decision and update rules. Preprocessing
uses no future items, and hyperparameter selection uses no future labels.
Appendix~D documents code versions, parameter mappings, initialization,
and protocol adaptations.

\begin{table*}[t]
\centering
\caption{Per-stream Macro-F1/AUC (\%) at 10\% and 20\% annotation
budgets. Bold marks the best result at the same setting.}
\label{tab:main_results}
\begingroup
\setlength{\tabcolsep}{6.5pt}
\renewcommand{\arraystretch}{1.05}
\small
\begin{tabular}{@{}lc*{7}{c}@{}}
\toprule
& & \multicolumn{7}{c}{Macro-F1 / AUC} \\
\cmidrule(l){3-9}
Stream & Budget & ReHedge & OALE & CogDQS & BOS & MTSGABL & DBAL & DSAAI \\
\midrule
AGGradual
& 10\% & \textbf{53.4}/\textbf{63.4} & 47.8/56.9 & 51.3/55.2 & 52.1/55.6 & 48.7/48.3 & 47.7/52.9 & 49.5/56.9 \\
& 20\% & 55.3/\textbf{66.8} & 48.0/57.6 & 50.2/62.3 & \textbf{55.4}/58.7 & 47.8/46.9 & 47.4/54.7 & 49.4/57.0 \\

AGSudden
& 10\% & 53.0/\textbf{60.7} & 48.8/56.8 & 52.3/56.6 & \textbf{53.5}/57.0 & 49.2/47.1 & 47.7/54.4 & 49.7/56.6 \\
& 20\% & \textbf{56.0}/\textbf{66.2} & 48.1/58.5 & 52.0/62.5 & 53.1/58.7 & 49.2/46.6 & 47.4/54.1 & 49.3/58.4 \\

SineGradual
& 10\% & 53.1/\textbf{72.1} & 52.2/68.5 & 56.5/59.1 & 58.1/59.9 & 50.3/46.0 & 48.8/67.3 & \textbf{58.6}/67.6 \\
& 20\% & 55.3/\textbf{74.6} & 56.2/71.7 & 56.1/59.1 & \textbf{61.2}/65.1 & 50.9/45.6 & 52.0/73.7 & 58.0/67.4 \\

SineSudden
& 10\% & 57.2/\textbf{72.4} & 50.6/66.9 & \textbf{58.2}/59.8 & 57.6/58.1 & 50.1/44.7 & 51.1/71.5 & 57.1/64.4 \\
& 20\% & 56.4/\textbf{74.9} & 57.7/72.7 & 56.2/58.6 & \textbf{62.2}/65.0 & 51.6/45.7 & 54.8/74.5 & 57.4/64.2 \\

RandomTreeGradual
& 10\% & \textbf{54.1}/\textbf{63.8} & 48.3/58.8 & 50.8/54.9 & 49.0/55.2 & 51.3/48.2 & 50.1/51.8 & 50.1/58.0 \\
& 20\% & \textbf{60.5}/\textbf{73.3} & 48.6/63.9 & 50.7/55.2 & 50.9/60.9 & 51.1/47.4 & 48.3/56.7 & 52.1/61.7 \\

RandomTreeSudden
& 10\% & \textbf{55.9}/63.7 & 53.6/\textbf{67.5} & 51.2/57.7 & 49.3/57.0 & 51.9/52.9 & 48.5/65.1 & 51.2/59.3 \\
& 20\% & \textbf{60.7}/\textbf{70.5} & 51.7/70.0 & 49.7/57.4 & 50.9/59.2 & 52.1/53.8 & 47.5/63.1 & 52.5/62.6 \\
\midrule

Ozone
& 10\% & \textbf{56.9}/\textbf{66.3} & 50.0/58.7 & 52.6/65.4 & 56.1/55.4 & 48.4/45.4 & 53.0/53.3 & 53.2/66.3 \\
& 20\% & \textbf{57.2}/69.4 & 48.6/\textbf{71.3} & 55.3/71.2 & 56.4/56.0 & 48.4/43.8 & 48.3/52.3 & 53.8/68.6 \\

GMSC
& 10\% & \textbf{59.1}/\textbf{75.2} & 57.6/70.6 & 58.6/57.0 & 58.1/60.8 & 54.1/55.9 & 49.3/52.1 & 52.8/61.1 \\
& 20\% & 58.3/\textbf{77.0} & 51.9/68.4 & \textbf{60.4}/58.5 & 58.7/64.7 & 57.3/65.1 & 52.9/58.3 & 51.9/61.6 \\

PAKDD
& 10\% & \textbf{55.1}/\textbf{60.1} & 52.1/54.0 & 50.9/52.5 & 51.5/53.0 & 50.4/50.2 & 45.3/50.2 & 48.9/53.0 \\
& 20\% & \textbf{53.6}/\textbf{59.5} & 53.3/56.7 & 51.5/53.3 & 50.9/53.7 & 50.4/51.2 & 44.8/48.6 & 48.8/52.5 \\

Weather
& 10\% & 69.3/78.3 & 67.4/76.9 & \textbf{73.8}/\textbf{81.1} & 66.1/71.1 & 58.1/66.3 & 40.7/52.2 & 61.4/66.4 \\
& 20\% & 69.9/79.5 & 67.8/77.6 & \textbf{75.1}/\textbf{83.4} & 67.5/74.3 & 53.4/61.8 & 46.7/54.4 & 61.7/66.9 \\

Spam
& 10\% & \textbf{86.8}/\textbf{93.0} & 82.6/92.5 & 78.7/84.7 & 78.9/79.5 & 25.0/51.3 & 84.0/91.9 & 74.1/80.8 \\
& 20\% & \textbf{90.5}/\textbf{95.3} & 85.1/92.9 & 83.7/90.4 & 80.7/80.8 & 25.0/51.2 & 84.1/90.6 & 77.5/84.1 \\

Phishing
& 10\% & \textbf{91.7}/\textbf{97.3} & 91.7/96.5 & 74.0/81.0 & 88.0/91.1 & 66.2/70.6 & 88.5/93.8 & 78.1/85.0 \\
& 20\% & \textbf{92.9}/\textbf{98.1} & 92.1/97.2 & 76.8/84.0 & 89.4/93.2 & 64.7/69.8 & 90.4/95.9 & 78.3/85.3 \\

Electricity
& 10\% & \textbf{88.2}/\textbf{95.3} & 79.0/82.5 & 66.9/67.9 & 75.4/81.6 & 59.6/66.1 & 73.7/78.2 & 74.7/79.0 \\
& 20\% & \textbf{89.1}/\textbf{96.0} & 78.9/82.4 & 67.1/68.0 & 76.5/83.1 & 56.4/62.9 & 76.8/81.3 & 75.8/80.0 \\

LUData
& 10\% & 79.9/\textbf{89.0} & 84.5/84.1 & 54.3/60.2 & 82.6/87.8 & 41.6/61.4 & \textbf{86.6}/86.7 & 77.3/85.3 \\
& 20\% & 88.9/\textbf{96.2} & 87.0/88.5 & 56.8/62.5 & 86.6/91.5 & 35.7/58.7 & \textbf{95.7}/94.5 & 76.6/84.6 \\
\midrule
Average
& 10\% & \textbf{65.3}/\textbf{75.0} & 61.9/70.8 & 59.3/63.8
& 62.6/65.9 & 50.4/53.9 & 58.2/65.8 & 59.8/67.1 \\
& 20\% & \textbf{67.5}/\textbf{78.4} & 62.5/73.5 & 60.1/66.2
& 64.3/68.9 & 49.6/53.6 & 59.8/68.1 & 60.2/68.2 \\

Avg.\ Rank
& 10\% & \textbf{1.71}/\textbf{1.21} & 4.00/2.50 & 3.75/4.86
& 3.21/4.14 & 5.64/6.79 & 5.21/4.71 & 4.46/3.79 \\
& 20\% & \textbf{1.86}/\textbf{1.21} & 3.64/2.64 & 4.00/4.50
& 3.07/3.93 & 5.71/6.57 & 5.43/4.50 & 4.29/4.64 \\
\bottomrule
\end{tabular}
\endgroup
\end{table*}

\paragraph{Metrics and statistical analysis.}
Primary metrics are Macro-F1 and AUC; Minority-F1 is a fixed-class
ablation diagnostic. Only purchased labels are exposed online; full
labels score the recorded pre-query predictions afterward. Results are
averaged over five seeds per stream--budget setting; released DBAL code fixes its seed, so its values are single runs whose run-to-run variability is not averaged out (Appendix~D.3). With streams as paired units ($n=14$),
two-sided Wilcoxon signed-rank tests compare ReHedge against each
baseline under Holm correction across six comparisons; Friedman
tests compare all seven systems (Appendix~D).

\subsection{Performance at Nominal Budgets}

\paragraph{Per-stream results.}
Table~\ref{tab:main_results} reports all 14 streams. At 10\%, ReHedge
achieves the highest Macro-F1 on 9 streams and the highest AUC on 12;
at 20\%, on 8 and 12. It leads AUC on five of six synthetic streams at
10\% and all six at 20\%, covering both gradual and sudden drift.
Weather is the only persistent exception on both metrics: CogDQS leads
both metrics at both budgets, with ReHedge second. On this moderately
imbalanced stream ($\mathrm{IR}=2.19$), $\delta_t$ stays smaller than on
the highly imbalanced streams, so candidate generation relies more on
model-based utility, which may favor CogDQS's density-based queries
here. The remaining AUC exceptions are RandomTreeSudden at 10\% and
Ozone at 20\%; Macro-F1 losses are otherwise more scattered. ReHedge's
gains are therefore broad but nonuniform, and more consistent for AUC
than for hard class decisions.

\paragraph{Aggregate effect and significance.}
ReHedge obtains mean Macro-F1/AUC of 65.3/75.0 at 10\% and 67.5/78.4 at
20\%, exceeding the strongest baseline means by 2.7/4.2 and 3.2/4.9
points, with the lowest mean ranks throughout. After Holm correction, it
significantly outperforms all six baselines in AUC at both budgets
(adjusted $p\leq0.0013$). For Macro-F1, it significantly outperforms four
of six baselines at 10\% (adjusted $p\leq0.0161$, with BOS and CogDQS
borderline at $p=0.0591$) and five of six at 20\% (adjusted
$p\leq0.0332$, with BOS at $p=0.0580$). Friedman tests reject equal
performance in every setting ($p<3\times10^{-5}$ for Macro-F1,
$p<3\times10^{-9}$ for AUC).

\begin{table}[t]
\centering
\caption{Matched-cost results at nominal 10\% budget. ReHedge matches
BOS/DBAL per run and MTSGABL's mean rate; 14-stream means (0--1 scale).}
\label{tab:matched_cost}
\small
\begin{tabular}{lccc}
\toprule
Method & Cost (\%) & Macro-F1 & AUC \\
\midrule
MTSGABL & 0.62 & 0.5035 & 0.5389 \\
ReHedge (matched) & 0.60 & \textbf{0.5084} & \textbf{0.5813} \\
\midrule
DBAL & 10.13 & 0.5822 & 0.6582 \\
ReHedge (matched) & 10.12 & \textbf{0.6526} & \textbf{0.7500} \\
\midrule
BOS & 9.91 & 0.6258 & 0.6595 \\
ReHedge (matched) & 9.90 & \textbf{0.6455} & \textbf{0.7437} \\
\bottomrule
\end{tabular}
\end{table}

\subsection{Cost Audit and Matched-Cost Comparison}
\begin{figure*}[t]
\centering
\includegraphics[width=\textwidth]{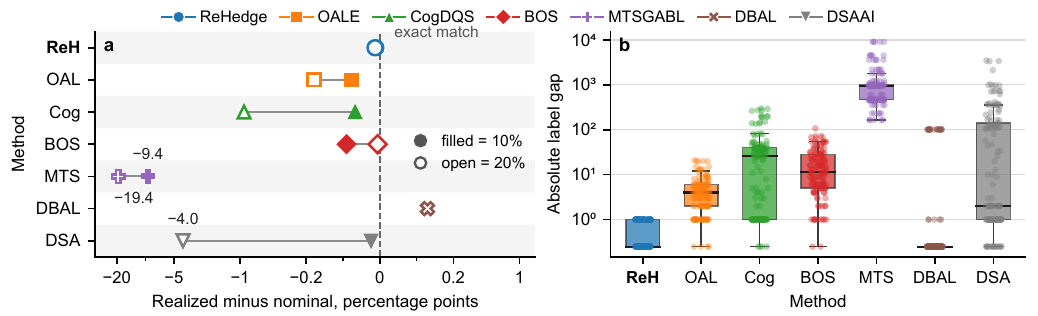}
\caption{Annotation-cost audit at 10\% and 20\% nominal budgets across
14 streams (five seeds per stochastic method; one deterministic run per
stream for DBAL). (a) Mean realized-minus-nominal rate (percentage
points; filled/open: 10\%/20\%; dashed line: exact match). (b) Pooled
absolute label gaps $|N_T-K|$ (zeros plotted at 0.25 on the log scale).}
\label{fig:budget_audit}
\end{figure*}

Nominal budgets can hide unequal supervision when initialization is
uncharged or native query rules drift from targets
(Figure~\ref{fig:budget_audit}). MTSGABL stays below 1\% at both
budgets; at 20\%, DSAAI and CogDQS realize 16.0\% and 19.1\%, whereas
DBAL overspends by up to 102 labels. Across all 140 runs at both
budgets, ReHedge stays within one label of its target
(Proposition~\ref{prop:budget}), confirming that nominal budgets do not
ensure equal realized supervision. At 10\%, we rerun ReHedge against the
three most deviating baselines (Table~\ref{tab:matched_cost}), matching
BOS per stream and seed, deterministic DBAL per stream, and MTSGABL only
at its 14-stream mean rate (0.62\%) so its near-warm-start spending
leaves active querying operative on long streams. ReHedge leads both
metrics in all three pairs, gaining 7.0/9.2 Macro-F1/AUC points over
DBAL, 2.0/8.4 over BOS, and 0.5/4.2 over MTSGABL (at 0.60\% realized
cost). Thus ReHedge's gains do not stem solely from unequal annotation
use.

\begin{figure*}
    \centering
    \includegraphics[width=\textwidth]
    {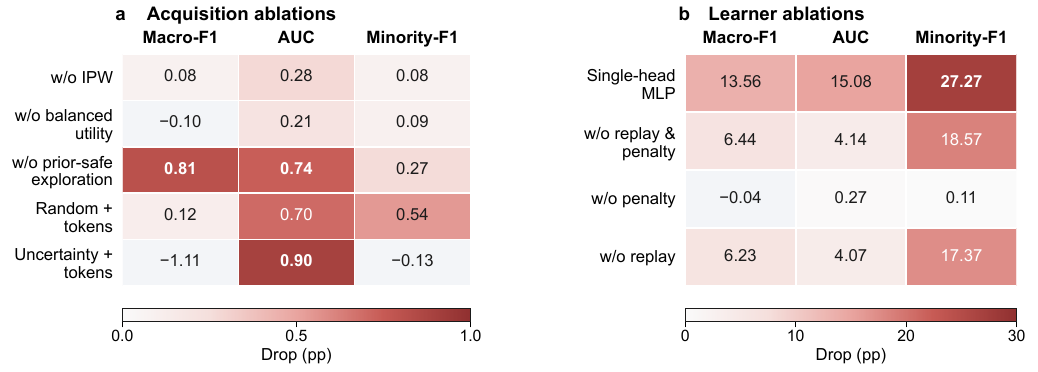}
\caption{Component ablations of ReHedge at the 10\% budget.
Mean drops (percentage points) from the full configuration across 14 streams and five seeds for \textbf{(a)} acquisition or \textbf{(b)} learner components; panel (a) fixes the learner and token gate, (b) fixes acquisition and the purchased-label sequence. Panels use separate color scales; complete results in Appendix Tables~5 and~6.}
    \label{fig:ablation_summary}
\end{figure*}

\noindent \textbf{Acquisition.}
Fixing the learner and token gate (Figure~\ref{fig:ablation_summary}a;
Appendix Table~5), removing prior-safe exploration gives the largest
component Macro-F1 drop (0.81 points), cuts AUC by 0.74, and raises
composition error by 68\% (0.0234 to 0.0392). Removing IPW or balanced utility barely shifts Macro-F1 (full minus ablated: $+0.08$/$-0.10$) while costing 0.28/0.21 AUC points. Random and uncertainty sampling,
both token-gated, cut AUC by 0.70 and 0.90 points; random lowers
Minority-F1 by 0.54, whereas uncertainty raises Macro-F1 by 1.11 but
worsens composition error to 0.0385. Acquisition effects are thus modest
and clearest in AUC and composition tracking, at no extra label cost.

\noindent \textbf{Learner.}
Fixing acquisition and purchased labels
(Figure~\ref{fig:ablation_summary}b; Appendix Table~6), a single-head
MLP drops Macro-F1/AUC/Minority-F1 by 13.56/15.08/27.27 points; removing
replay plus penalty costs 6.44/4.14/18.57, replay alone
6.23/4.07/17.37, and penalty alone $-0.04$/0.27/0.11. Against
fixed-uniform heads, ReHedge leads on 10/14, 7/14, and 10/14 streams
without Holm-significant differences ($p\geq0.518$). Most gains
therefore come from multi-depth aggregation and balanced replay rather
than adaptive Hedge weights, as the $2\times2$ study confirms
(Appendix~F.3).

\subsection{Efficiency and Limitations}
\noindent \textbf{Efficiency.}
On CPU, ReHedge averaged 47.9/77.4\,s per stream at 10\%/20\%
(2.7/4.3$\times$ the slowest baseline), driven by 20-head inference and
replay updates that scale with realized labels; spanning PyTorch,
Python, and Java backends, these figures reflect concrete
implementations rather than normalized complexity (Appendix~G).

\noindent \textbf{Limitations.}
ReHedge assumes binary streams and a known horizon $T$, guaranteeing one-label tightness only at termination. Moreover, candidate-level IPW only partially debiases cumulative composition and can lag abrupt prior shifts, while extreme estimated imbalance shifts querying toward content-agnostic budget spending.

\section{Conclusion}
We introduced ReHedge, pairing a multi-depth Hedge learner and class-balanced replay with propensity-weighted acquisition for imbalanced drifting streams under a strict prequential protocol with audited budgets. Across 14 streams and six baselines, ReHedge achieved the highest mean Macro-F1 and AUC at both 10\% and 20\% budgets while matching each label target within one label. Cost audits exposed substantial budget deviations in several baselines, underscoring the need to report performance alongside realized annotation cost; matched-cost reruns confirmed that ReHedge's gains are not due solely to unequal supervision, and ablations identified multi-depth aggregation and balanced replay as the primary drivers. Gains were nonuniform across streams, with adaptation remaining the main overhead. Future work includes more efficient updates, horizon-free anytime budget control, and multiclass prior tracking.

\section*{Acknowledgments}
This work was supported by the Youth Program C of Hunan Provincial Natural Science Foundation of China (Grant No. 2026JJ60048) and the National Natural Science Foundation of China (Grant No. 72401288).

\bibliography{aaai2027}

\clearpage
\appendix
\setcounter{secnumdepth}{2}

\appendix

\setcounter{table}{0}
\setcounter{figure}{0}
\setcounter{algorithm}{0}
\twocolumn[%
  \begin{center}
  {\LARGE\bfseries ReHedge Technical Appendix}\\ \vspace{6pt}
  {\large ReHedge: Replay-Enhanced Hedge for Active Learning Under Audited Annotation Budgets on Imbalanced \\ Drifting Streams}
  \end{center}
  \vspace{1em}
  \begin{quote}
  \small
  This technical appendix accompanies the AAAI 2027 paper as its extended
  version, providing the complete online algorithm, deferred proofs,
  implementation details, baseline parameter mappings, experimental
  protocols, and additional results omitted from the conference paper.
  Appendix sections, algorithms, tables, and figures use their own numbering
  matching the explicit references in the main text.
  \end{quote}
  \vspace{0.8em}\hrule\vspace{1.2em}
]

\section{Strict Budget Protocol and Notation}
\label{app:budget_protocol}

This section formalizes the causal information constraint and the annotation
accounting used throughout the experiments. The protocol applies to every
compared system, whereas the one-label-tight spending guarantee is specific
to ReHedge.

\subsection{Causal Information Constraint}

Let $\mathcal H_{t-1}$ denote the interaction history available before item
$t$. It contains previous inputs, recorded predictions, query decisions, and
labels revealed by earlier queries. An admissible learner constructs its
prediction and query decision as
\begin{equation}
\hat y_t=f_t(x_t,\mathcal H_{t-1}),
\qquad
Q_t=g_t(x_t,\mathcal H_{t-1},\hat y_t),
\label{eq:appendix_causal_order}
\end{equation}
possibly using internal randomness that is conditionally independent of
$y_t$. The current label is revealed only when $Q_t=1$ and only after both
$\hat y_t$ and $Q_t$ have been recorded. If a method uses a warm-start
prefix of length $n_0$, then $Q_t=1$ for $t\le n_0$, but the prediction is
still recorded before reveal and every prefix label is charged. A method
whose native protocol has no warm start uses $n_0=0$ and receives no free
labels. Thus protocol differences in initialization do not change the
prequential order or disappear from the realized-cost audit.

For ReHedge, $\mathcal F_{t-1}\subseteq\mathcal H_{t-1}$ denotes the internal
state used by the acquisition and adaptation modules, including model
parameters, replay buffers, cumulative class masses, and token balance.

\subsection{Budget Accounting and Boundary Cases}

For ReHedge with nominal annotation ratio $B\in(0,1)$ and stream length
$T$, the total allocation is $K=\lfloor BT\rfloor$. Its charged
initialization length and active annotation rate are
\begin{equation}
n_0=\min\{n_{\mathrm{init}},K\},
\qquad
b=\frac{K-n_0}{T-n_0}.
\label{eq:appendix_active_budget}
\end{equation}
Because $K<T$, we have $n_0<T$, so the denominator is positive. If $K=0$,
then $n_0=b=0$ and no labels are acquired. Otherwise, token settlement gives
\begin{equation}
0\le K-N_T\le 1,
\label{eq:appendix_budget_gap}
\end{equation}
where $N_T=\sum_{t=1}^{T}Q_t$ is the realized number of purchased labels.
ReHedge therefore never exceeds the allocation and leaves at most one label
unused.

\subsection{Notation}
Table~\ref{tab:notation} collects the notation shared by the protocol
of Appendix~A, the proofs of Appendix~B, and Algorithm~1. Subscript
$t$ always denotes the value available at, or produced by, step $t$;
in particular, quantities subscripted $t-1$ are part of the pre-query
state and never depend on the current label $y_t$. Estimated
quantities carry a hat ($\hat\pi_{t,c}$, $\hat y_t$), population
quantities do not ($\pi_{t,c}$, $\bar\pi_{t,c}$), and calligraphic
symbols denote sets or collections ($\mathcal H_{t-1}$,
$\mathcal F_{t-1}$, $\mathcal R_t$, $\mathcal B_c$). Two symbols are
deliberately reused with distinct meanings distinguished by their
arguments: $w$ alone is the per-class FIFO capacity, whereas
$w_{t,c}$ is the rarity weight of Eq.~(3) in the main paper.
Head-specific quantities carry the head index $j\in\{1,\ldots,J\}$.
\begin{table*}[t]
\centering
\caption{Notation used in the protocol, algorithm, and deferred proofs.}
\label{tab:notation}
\small
\setlength{\tabcolsep}{5pt}
\renewcommand{\arraystretch}{1.08}
\begin{tabular}{@{}lp{0.34\textwidth}lp{0.34\textwidth}@{}}
\toprule
Symbol & Definition & Symbol & Definition \\
\midrule
$T$ & Stream horizon
& $t$ & Current time step, $t\in\{1,\ldots,T\}$ \\
$x_t\in\R^d$ & Feature vector observed at time $t$
& $y_t\in\{0,1\}$ & Binary class label \\
$P_t(x,y)$ & Data distribution at time $t$
& $\pi_{t,c}$ & Instantaneous prior probability of class $c$ \\
$\bar\pi_{t,c}$ & Average class prior up to time $t$
& $\hat y_t$ & Prediction recorded before querying $y_t$ \\
$\mathcal H_{t-1}$ & Complete interaction history before time $t$
& $\mathcal F_{t-1}$ & ReHedge internal state before time $t$ \\
$p_t(c)$ & Pre-query predictive probability for class $c$
& $\epsilon$ & Numerical floor for inverse propensity weighting \\
$B$ & Nominal annotation budget ratio
& $K=\lfloor BT\rfloor$ & Total nominal label allocation \\
$n_{\mathrm{init}}$ & Prespecified initialization length
& $n_0$ & Charged initialization length \\
$b$ & Active annotation rate after initialization
& $N_t$ & Number of labels purchased through time $t$ \\
$\rho_t$ & Candidate probability
& $Z_t$ & Bernoulli candidate indicator \\
$S_t$ & Candidate-triggered purchase indicator
& $F_t$ & Initialization or forced-purchase indicator \\
$Q_t=S_t+F_t$ & Realized query indicator
& $h_t$ & Token balance after time $t$ \\
$u_t=h_{t-1}+b$ & Token balance before settlement
& $M_{t,c}$ & Propensity-adjusted cumulative mass for class $c$ \\
$\hat\pi_{t,c}$ & Estimated pre-query composition
& $w_{t,c}$ & Rarity weight for class $c$ \\
$U_t$ & Class-balanced risk utility
& $a_t$ & Utility-derived active probability \\
$\delta_t$ & Estimated binary class-composition gap
& $J$ & Number of prediction heads \\
$\mathcal B_c$ & FIFO buffer of purchased class-$c$ item indices
& $\lambda$ & SMOTE interpolation coefficient \\
$\alpha_{t,j}$ & Hedge weight of head $j$
& $\mathcal R_t$ & Replay batch built after a purchase \\
$r_t$ & Number of items in $\mathcal R_t$
& $C_{t,c}$ & Purchased-label count for class $c$ \\
$I^{\mathrm{miss}}_{t,j}$ & Minority-anchor miss by head $j$
& $\ell_{t,j}$ & Bounded pre-update loss of head $j$ \\
$(\eta,\gamma,s)$ & Hedge loss rate, minority penalty, and smoothing
& $(w,m)$ & FIFO capacity and per-class replay cap \\
\bottomrule
\end{tabular}
\end{table*}

\section{Deferred Proofs}
\label{app:proofs}

\subsection{Candidate-level conditional identity}
\label{app:ipw-proof}

At an eligible active decision with a full token, $S_t=Z_t$ and
$Z_t\sim\mathrm{Bernoulli}(\rho_t)$. If
$\rho_t\geq\epsilon$, then, for every class $c$,
\begin{equation}
\E\!\left[
  \frac{S_t}{\max\{\rho_t,\epsilon\}}\Ind{y_t=c}
  \,\middle|\,
  x_t,y_t,\mathcal F_{t-1}
\right]
=\Ind{y_t=c}.
\label{eq:appendix_ipw_claim}
\end{equation}

\begin{proof}
Because $\rho_t$ is computed from $(x_t,\mathcal F_{t-1})$, it is
measurable with respect to the information available before the current
label is revealed. Conditional on this information, $Z_t$ is drawn
independently of $y_t$. At an eligible decision $S_t=Z_t$, and
$\rho_t\geq\epsilon$ implies
$\max\{\rho_t,\epsilon\}=\rho_t$. Therefore,
\begin{align*}
&\E\!\left[
  \frac{S_t}{\rho_t}\Ind{y_t=c}
  \,\middle|\,
  x_t,y_t,\mathcal F_{t-1}
\right] \\
&\qquad =
\frac{\Ind{y_t=c}}{\rho_t}
\E[Z_t\mid x_t,\mathcal F_{t-1}]
=\Ind{y_t=c}.
\end{align*}
\end{proof}

\paragraph{Scope of the result.}
Equation~\eqref{eq:appendix_ipw_claim} applies only to the
candidate-triggered component at eligible decisions. Initialization and
forced catch-up purchases receive unit weight and are not covered by this
identity. Consequently, the result does not establish unbiasedness of the
complete realized query process $Q_t$. Self-normalization, Laplace
initialization, and token settlement further make $\hat\pi_t$ a stabilized
estimate of cumulative class composition rather than an unbiased estimate
of the instantaneous prior under arbitrary drift. If $\rho_t=0$, the
candidate has no positive acquisition support and the proposition does
not apply.

\subsection{One-Label-Tight Budget Settlement}
\label{app:budget-proof}

Assume $0\leq n_0\leq K<T$, initialize $h_{n_0}=0$, and define
\begin{equation}
\begin{aligned}
u_t &= h_{t-1}+b,\\
S_t &= \Ind{u_t\geq1}Z_t,\\
F_t &= \Ind{u_t\geq2}(1-Z_t),\\
Q_t &= S_t+F_t,\\
h_t &= u_t-Q_t,
\end{aligned}
\label{eq:appendix_token_rule}
\end{equation}
for $t=n_0+1,\ldots,T$, where
$b=(K-n_0)/(T-n_0)$. Then $0\leq h_t<2$ at every active step and
$N_T\in\{K-1,K\}$.

\begin{proof}
We first establish the balance bound by induction. It holds initially
because $h_{n_0}=0$. Suppose $0\leq h_{t-1}<2$. Since
$0\leq b\leq1$, we have $0\leq u_t<3$.

If $u_t<1$, then $S_t=F_t=Q_t=0$, and hence
$h_t=u_t\in[0,1)$. If $1\leq u_t<2$, then $F_t=0$ and
$Q_t=S_t=Z_t$, which gives $h_t=u_t-Z_t\in[0,2)$. Finally, if
$2\leq u_t<3$, then
\[
S_t+F_t=Z_t+(1-Z_t)=1,
\]
so $h_t=u_t-1\in[1,2)$. Thus $0\leq h_t<2$ in every case.

Telescoping the balance recursion over the $T-n_0$ active steps yields
\begin{align*}
h_T
&=(T-n_0)b-\sum_{t=n_0+1}^{T}Q_t\\
&=(K-n_0)-(N_T-n_0)
=K-N_T.
\end{align*}
Both $K$ and $N_T$ are integers. Since $h_T\in[0,2)$, it follows that
$h_T\in\{0,1\}$ and therefore $N_T\in\{K-1,K\}$.
\end{proof}

The guarantee applies to the terminal annotation count. It does not
assert that every intermediate prefix exactly matches its proportional
allocation, nor does it establish that the purchased items are optimal
for prediction.

\section{Algorithm and Implementation}
\label{app:complete_algorithm}

Algorithm~\ref{alg:rehedge_appendix} gives the complete causal order used by
ReHedge. The state at the beginning of step $t$ contains only information
available through step $t-1$. In particular, the standardizer is fitted to a
sliding window of preceding inputs, the class masses use earlier purchased
labels, and the replay buffers contain only earlier purchases. The current
label is not accessed until $Q_t=1$ has been recorded.

\begin{algorithm*}[t]
\caption{Complete ReHedge online procedure}
\label{alg:rehedge_appendix}
\begin{algorithmic}[1]
\REQUIRE Stream length $T$, budget $B$, warm-start cap $n_{\mathrm{init}}$,
network parameters $(H,d_0)$, FIFO capacity $w$, replay cap $m$, and
Hedge parameters $(\beta,\gamma,s)$
\STATE $K\gets\lfloor BT\rfloor$;
$n_0\gets\min\{n_{\mathrm{init}},K\}$;
$b\gets(K-n_0)/(T-n_0)$; $\eta\gets-\log\beta$
\STATE Initialize network parameters $\theta$;
$\alpha_j\gets1/J$; $M_c\gets1$; $C_c\gets0$;
$\mathcal B_c\gets\emptyset$; $h\gets0$
\FOR{$t=1,\ldots,T$}
  \STATE Transform $x_t$ with the standardizer fitted to preceding inputs
  \STATE Compute all head outputs, form $p_t$, and record
  $\hat y_t=\argmax_c p_t(c)$
  \IF{$t\le n_0$}
    \STATE $S_t\gets0$; $F_t\gets1$; $Q_t\gets1$
    \COMMENT{charged warm start}
  \ELSE
    \STATE $u_t\gets h+b$;
    $\hat\pi_{t,c}\gets M_c/\sum_k M_k$;
    $w_{t,c}\gets\min_k\hat\pi_{t,k}/\hat\pi_{t,c}$
    \STATE $U_t\gets\sum_{c\ne\hat y_t}p_t(c)w_{t,c}$;
    $a_t\gets\min\{1,2U_t\}$;
    $\delta_t\gets|\hat\pi_{t,0}-\hat\pi_{t,1}|$
    \STATE $\rho_t\gets\delta_t+(1-\delta_t)a_t$;
    draw $Z_t\sim\mathrm{Bernoulli}(\rho_t)$
    \STATE $S_t\gets\Ind{u_t\ge1}Z_t$;
    $F_t\gets\Ind{u_t\ge2}(1-Z_t)$;
    $Q_t\gets S_t+F_t$;
    $h\gets u_t-Q_t$
  \ENDIF
  \IF{$Q_t=1$}
    \STATE Reveal $y_t$ and append its raw item index to the FIFO buffer
    $\mathcal B_{y_t}$
    \STATE Build $\mathcal R_t$ from purchased items
    \COMMENT{anchor only during warm start; at most $2m$ items otherwise}
    \STATE Cache each head's pre-update loss $\ell_{t,j}$ and
    minority-anchor miss $I^{\mathrm{miss}}_{t,j}$
    \STATE Take one AdamW step on the $\alpha$-weighted replay loss; clip the
    gradient norm at $5$
    \STATE $\alpha'_j\gets\alpha_j
    \exp(-\eta\ell_{t,j}-\gamma I^{\mathrm{miss}}_{t,j})$;
    floor at $s/J$ and normalize
    \STATE $C_{y_t}\gets C_{y_t}+1$
    \IF{$S_t=1$}
      \STATE $M_{y_t}\gets M_{y_t}+1/\max\{\rho_t,10^{-12}\}$
    \ELSE
      \STATE $M_{y_t}\gets M_{y_t}+1$
      \COMMENT{warm-start or forced purchase}
    \ENDIF
  \ENDIF
  \STATE Add the raw $x_t$ to the causal standardizer window
\ENDFOR
\RETURN All pre-query predictions, acquisition records, and realized cost
\end{algorithmic}
\end{algorithm*}

\subsection{Replay Construction and Update Order}

After a purchase of class $c$, the current index is first appended to
$\mathcal B_c$. During the charged warm start, the update batch contains only
the current anchor. At later purchases, ReHedge retains the anchor and draws
up to $m-1$ same-class interpolants between it and previously purchased
members of $\mathcal B_c$. From the opposite-class buffer it draws up to $m$
interpolants between purchased endpoints; when only one opposite-class item
is available, that real item is sampled with replacement. Let $n_s$ and
$n_o$ be the available same- and opposite-class additions and set
$k=\min\{1+n_s,n_o\}$. If $k>0$, the batch contains the anchor, $k-1$
same-class additions, and $k$ opposite-class additions. If $k=0$, it contains
the anchor alone. Hence every nontrivial replay batch is class balanced and
$|\mathcal R_t|\le2m$.

All replay vectors are transformed by the same causal standardizer state used
for the current prediction; the standardizer observes the raw current input
only after querying and adaptation. The head losses and anchor predictions
used by the Hedge update are cached before the AdamW step. The optimizer step
is then taken, after which the cached losses update the mixture weights and
the purchased-class count is incremented. This order makes the code-level
minority definition depend on counts strictly preceding the current anchor.

\subsection{Fixed Configuration and Complexity}
The reported experiments use $H=20$ hidden layers of width 128, attach a head
from depth $d_0=1$ onward ($J=20$), and set $\beta=0.99$, $\gamma=0.5$, and
$s=0.2$. Hidden layers use ReLU activations, and AdamW uses weight decay
$0.01$ with $(\beta_1,\beta_2)=(0.9,0.999)$, $\epsilon_{\mathrm{opt}}=10^{-8}$,
and global gradient $\ell_2$-norm clipping at $5.0$. The two class buffers
each retain $w=10$ purchases, the replay cap is $m=3$, and each purchase
triggers one AdamW step with learning rate $10^{-3}$. All values were fixed
once before the reported runs and shared across every stream and budget. These
values were set a priori---following the Hedge Backpropagation defaults
(Sahoo et al., 2018) for $H$, $\beta$, $s$, and the $10^{-3}$ learning rate,
together with fixed untuned defaults for $(w,m,\gamma)$---and were not tuned
on the evaluated streams. The strict experiments use $n_{\mathrm{init}}=20$
and a causal standardization window of 100 inputs. No logit adjustment,
validation-tuned query threshold, or explicit drift detector is used.

Beyond network inference, acquisition requires $O(1)$ work per item and
stores two class masses and one token balance. The replay buffers require
$O(wd)$ memory. Each purchase adds one forward--backward update on at most
$2m$ items; thus the adaptation cost scales with realized rather than
nominal annotation use.

\section{Additional Experimental Details}
\label{app:experimental_details}

\subsection{Data Streams}

The benchmark contains six synthetic streams and eight streams from real
applications. All 14 are binary and are processed in their original temporal
order. Table~\ref{tab:dataset_statistics} reports the number of items,
features, and classes together with the imbalance ratio (IR), defined as the
number of majority-class items divided by the number of minority-class items.
The paper-facing synthetic names are fixed aliases for the exact CSVs
shared by every method. All six streams are River-generated: the
Agrawal, Sine, and RandomTree generators each yield one gradual and
one abrupt concept-drift stream, named AGGradual/AGSudden,
SineGradual/SineSudden, and RandomTreeGradual/RandomTreeSudden. One fixed
realization of each synthetic stream is shared by all methods and seeds; the
seed controls learner and query randomness, not a new stream draw.

\begin{table*}[t]
\centering
\caption{Statistics of the 14 data streams. Paper-facing synthetic names map
to the fixed source or controlled mechanism streams specified above.}
\label{tab:dataset_statistics}
\setlength{\tabcolsep}{9pt}
\renewcommand{\arraystretch}{1.05}
\begin{tabular}{lrrrrc}
\toprule
Stream & Items & Classes & Features & IR & Type \\
\midrule
AGGradual         & 5,000  & 2 & 9   & 9.00  & Synthetic \\
AGSudden          & 5,000  & 2 & 9   & 9.00  & Synthetic \\
SineGradual       & 4,870  & 2 & 4   & 10.20 & Synthetic \\
SineSudden        & 4,871  & 2 & 4   & 10.82 & Synthetic \\
RandomTreeGradual & 5,000  & 2 & 20  & 10.36 & Synthetic \\
RandomTreeSudden  & 5,000  & 2 & 20  & 8.94  & Synthetic \\
\midrule
Ozone       & 2,533  & 2 & 72  & 14.83 & Real \\
GMSC        & 5,000  & 2 & 10  & 15.39 & Real \\
PAKDD       & 5,055  & 2 & 35  & 3.94  & Real \\
Weather     & 18,159 & 2 & 8   & 2.19  & Real \\
Spam        & 6,213  & 2 & 499 & 2.00  & Real \\
Phishing    & 11,055 & 2 & 46  & 1.26  & Real \\
Electricity & 45,312 & 2 & 6   & 1.36  & Real \\
LUData      & 1,901  & 2 & 31  & 1.06  & Real \\
\bottomrule
\end{tabular}
\end{table*}

\subsection{Preprocessing and Information Use}

The last CSV column is mapped to the binary target and all preceding numeric
columns are retained as features. The supplied benchmark files are already
cleaned; no shuffling, global normalization, future-item imputation, or
future-label preprocessing is performed. GMSC and PAKDD are the fixed
study subsets listed in Table~\ref{tab:dataset_statistics}. ReHedge applies
the 100-item causal standardizer described in Appendix~C. External methods
receive the same rows and class mapping through their native numeric or ARFF
interfaces. Only purchased labels are exposed to learners during the stream.

\subsection{Baselines, Parameter Mappings, and Adapters}

We archive and evaluate the upstream baseline implementations at fixed
revisions under protocol-only causal adapters: DBAL commit \texttt{1066823}
and BOS commit \texttt{8e9a3d0} on MOA~2021.07.0 (OpenJDK~17.0.14), and the
SHA-256-pinned Awesome-OL source snapshot (\texttt{scikit-multiflow}~0.5.3;
exact file checksums in Appendix~G.2) for OALE, CogDQS, MTSGABL, and DSAAI.
Given nominal budget $B$ and total allocation $K=\lfloor BT\rfloor$, methods
with a 20-label warm start use charged initialization $n_0=\min\{20,K\}$ and
map the remaining budget to the active rate $b=\max(K-n_0,0)/\max(T-n_0,1)$:
\begin{itemize}
\item \textbf{OALE} (\texttt{clf\_OALE.py}): maps active rate to
\texttt{r}=$b$ with \texttt{NaiveBayes} base learners (\texttt{I}=150,
\texttt{s}=0.01, \texttt{theta}=0.4, \texttt{sigma}=0.01, \texttt{D}=10),
masking unqueried chunk-buffer targets (\texttt{A\_y}) so unpurchased labels
never enter chunk rebuilds;
\item \textbf{CogDQS} (\texttt{str\_CogDQS.py}): maps active rate to
\texttt{B}=$b$ with the upstream Broad Learning System (\texttt{BLS}:
\texttt{Nf}=\texttt{Ne}=\texttt{N1}=\texttt{N2}=10, sigmoid mapping,
\texttt{reg}=0.001) and \texttt{n}=1, \texttt{cw\_size}=10,
\texttt{window\_size}=200, \texttt{s}=0.01;
\item \textbf{MTSGABL} (\texttt{str\_MTSGQS.py}): pairs the same
\texttt{BLS} learner with \texttt{kappa}=2, \texttt{gamma}=0.4, and
\texttt{n\_capacity}=100, gated by the remaining budget allowance;
\item \textbf{DSAAI} (\texttt{str\_DSA\_AI.py}): pairs \texttt{BLS} with
\texttt{kappa}=3 and \texttt{gamma}=0.4, initialized from the 20-label
warm-start memory (deferring periodic refits only until both class memories
are non-empty) and gated by the remaining budget allowance;
\item \textbf{BOS} (\texttt{BudgetImbalancedOversampling}): has no warm-start
prefix ($n_0=0$, receiving no uncharged labels) and maps nominal budget
directly to \texttt{-b}~$B$ in both \texttt{BudgetImbalancedOversampling}
(with \texttt{HDVFDT}) and its native \texttt{FixedBM} budget manager;
\item \textbf{DBAL} (\texttt{moa.classifiers.active.DBAL}): uses
\texttt{HoeffdingTree} with charged grace period \texttt{-g}~20
($n_0=\min\{20,K\}$), active base rate \texttt{-m}~$b$, dynamic cap
\texttt{-z}~$\min(2b,1)$, and \texttt{-q}~100 \texttt{-r}~50 \texttt{-t}~0.8
\texttt{-f}~Default; its native drift response may still overspend and is
audited rather than silently clipped.
\end{itemize}
All baseline hyperparameters not stated above are kept at the defaults of the
archived implementations (DBAL commit \texttt{1066823}, BOS commit
\texttt{8e9a3d0}, and the SHA-256-pinned Awesome-OL snapshot).

For every adapter, the class score and prediction are recorded before the
current query and only acquired labels reach model updates. Apart from these
causal and accounting interfaces, native learners, resampling procedures,
ensembles, and drift mechanisms are retained. BOS uses five controlled random
seeds. The released DBAL class fixes its internal random seed to 42, so DBAL
is executed once per stream--budget cell and treated as one effective run;
duplicate table-shaped records, where present, are not interpreted as
independent repetitions.

\begin{table*}[t]
\centering
\caption{Per-stream Macro-F1 (\%) under annotation budgets of 3\% and 5\%.
ReH, OAL, Cog, BOS, MTS, DBA, and DSA denote ReHedge, OALE, CogDQS, BOS,
MTSGABL, DBAL, and DSAAI, respectively. Higher is better; bold marks the best
result for each stream and budget.}
\label{tab:low_f1}
\begingroup
\setlength{\tabcolsep}{3.2pt}
\renewcommand{\arraystretch}{1.06}
\small
\begin{tabular}{@{}l*{14}{c}@{}}
\toprule
& \multicolumn{7}{c}{3\% annotation budget}
& \multicolumn{7}{c}{5\% annotation budget} \\
\cmidrule(lr){2-8}\cmidrule(l){9-15}
Stream & ReH & OAL & Cog & BOS & MTS & DBA & DSA
       & ReH & OAL & Cog & BOS & MTS & DBA & DSA \\
\midrule
AGGradual & 50.7 & 48.1 & 49.6 & 48.2 & 48.9 & 48.8 & \textbf{50.8} & 51.6 & 49.1 & 50.9 & 49.5 & 48.9 & 47.4 & \textbf{52.0} \\
AGSudden & \textbf{49.7} & 48.6 & 49.6 & 49.7 & 49.3 & 47.9 & 48.4 & 50.8 & 47.9 & \textbf{51.4} & 51.0 & 49.6 & 47.4 & 50.3 \\
SineGradual & 56.7 & 51.9 & \textbf{58.1} & 55.9 & 55.5 & 47.6 & 54.9 & 56.0 & 52.9 & \textbf{57.4} & 57.2 & 53.1 & 56.9 & 55.4 \\
SineSudden & \textbf{57.9} & 52.5 & 56.9 & 54.0 & 57.8 & 55.4 & 52.9 & 53.6 & 53.8 & \textbf{58.1} & 53.3 & 54.9 & 52.7 & 52.4 \\
RandomTreeGradual & 48.3 & 48.3 & 52.2 & 47.8 & 50.7 & 48.4 & \textbf{52.9} & 50.2 & 48.6 & 50.2 & 48.4 & 50.0 & 48.4 & \textbf{51.2} \\
RandomTreeSudden & 48.9 & 50.6 & 52.2 & 48.4 & 51.6 & 47.6 & \textbf{55.9} & \textbf{54.9} & 53.4 & 51.5 & 48.6 & 51.2 & 48.1 & 54.4 \\
\midrule
Ozone & 48.4 & 48.4 & 56.5 & 49.1 & 48.6 & \textbf{61.9} & 57.4 & 52.0 & 49.9 & 49.5 & 53.5 & 48.4 & \textbf{58.2} & 53.0 \\
GMSC & 60.1 & 50.0 & 61.0 & 54.1 & \textbf{63.5} & 49.5 & 61.0 & 58.9 & \textbf{62.5} & 59.1 & 57.0 & 55.9 & 51.0 & 55.2 \\
PAKDD & \textbf{53.9} & 52.9 & 50.6 & 52.0 & 48.2 & 50.4 & 50.1 & \textbf{52.9} & 51.7 & 51.7 & 52.0 & 49.5 & 45.8 & 49.0 \\
Weather & 68.4 & 65.4 & \textbf{68.6} & 63.9 & 49.1 & 59.4 & 61.0 & 69.2 & 67.6 & \textbf{71.0} & 65.4 & 48.2 & 52.7 & 61.4 \\
Spam & 65.0 & 69.2 & \textbf{72.9} & 71.6 & 25.0 & 55.3 & 69.6 & \textbf{79.4} & 73.2 & 76.7 & 73.4 & 25.0 & 64.3 & 69.7 \\
Phishing & 86.7 & \textbf{90.3} & 69.4 & 81.3 & 49.8 & 89.5 & 76.7 & 89.8 & \textbf{90.6} & 71.6 & 86.1 & 67.2 & 90.2 & 78.5 \\
Electricity & \textbf{85.9} & 75.2 & 63.5 & 73.1 & 59.2 & 71.7 & 71.6 & \textbf{86.9} & 77.4 & 65.3 & 74.1 & 60.4 & 74.5 & 72.8 \\
LUData & 58.6 & 75.0 & 51.4 & 65.4 & 44.4 & \textbf{77.0} & 75.3 & 68.3 & \textbf{82.8} & 52.2 & 76.3 & 39.6 & 81.4 & 76.9 \\
\midrule
Average & \textbf{59.9} & 59.0 & 58.0 & 58.2 & 50.1 & 57.9 & 59.9 & \textbf{62.5} & 61.5 & 58.3 & 60.4 & 50.1 & 58.5 & 59.4 \\
\bottomrule
\end{tabular}
\endgroup
\end{table*}

\begin{table*}[t]
\centering
\caption{Per-stream AUC (\%) under annotation budgets of 3\% and 5\%.
Method abbreviations follow Table~\ref{tab:low_f1}. Higher is better; bold
marks the best result for each stream and budget.}
\label{tab:low_auc}
\begingroup
\setlength{\tabcolsep}{3.2pt}
\renewcommand{\arraystretch}{1.06}
\small
\begin{tabular}{@{}l*{14}{c}@{}}
\toprule
& \multicolumn{7}{c}{3\% annotation budget}
& \multicolumn{7}{c}{5\% annotation budget} \\
\cmidrule(lr){2-8}\cmidrule(l){9-15}
Stream & ReH & OAL & Cog & BOS & MTS & DBA & DSA
       & ReH & OAL & Cog & BOS & MTS & DBA & DSA \\
\midrule
AGGradual & 53.7 & \textbf{55.7} & 50.2 & 49.9 & 49.0 & 53.0 & 53.8 & 56.1 & 56.5 & 50.1 & 51.3 & 47.9 & 53.3 & \textbf{57.2} \\
AGSudden & 53.5 & \textbf{55.4} & 50.5 & 51.8 & 48.8 & 48.3 & 53.4 & 55.3 & \textbf{55.4} & 51.5 & 53.4 & 47.0 & 52.5 & 55.1 \\
SineGradual & \textbf{71.3} & 62.7 & 55.5 & 54.4 & 57.9 & 48.3 & 60.7 & 57.2 & 66.3 & 60.6 & 57.8 & 50.0 & \textbf{72.4} & 59.5 \\
SineSudden & 67.2 & 59.9 & 55.9 & 52.8 & 59.5 & \textbf{69.8} & 59.9 & \textbf{66.6} & 64.8 & 58.2 & 53.7 & 52.4 & 66.1 & 61.6 \\
RandomTreeGradual & 48.3 & 58.9 & 52.0 & 51.3 & 49.0 & 57.6 & \textbf{59.5} & 52.6 & \textbf{59.3} & 50.9 & 53.6 & 48.9 & 55.8 & 55.0 \\
RandomTreeSudden & 55.9 & 61.0 & 52.6 & 49.9 & 56.0 & 58.8 & \textbf{63.9} & 60.1 & \textbf{62.9} & 54.1 & 53.2 & 54.3 & 62.5 & 62.6 \\
\midrule
Ozone & 50.7 & 51.1 & 71.5 & 53.5 & 63.0 & 61.7 & \textbf{72.6} & 58.4 & 52.8 & 58.8 & 52.5 & 45.8 & 55.1 & \textbf{64.3} \\
GMSC & \textbf{71.9} & 64.0 & 65.0 & 54.6 & 70.0 & 50.9 & 66.6 & \textbf{74.7} & 69.6 & 58.6 & 60.9 & 57.8 & 53.1 & 63.0 \\
PAKDD & \textbf{56.8} & 53.3 & 52.4 & 52.4 & 47.4 & 50.0 & 54.1 & \textbf{57.6} & 53.1 & 54.6 & 52.6 & 50.1 & 48.6 & 52.3 \\
Weather & \textbf{76.1} & 74.4 & 75.1 & 67.9 & 53.2 & 65.3 & 66.8 & 77.0 & 77.1 & \textbf{77.8} & 70.2 & 50.9 & 59.5 & 66.7 \\
Spam & \textbf{83.9} & 83.6 & 78.8 & 71.1 & 51.6 & 75.5 & 79.6 & \textbf{88.9} & 86.9 & 83.2 & 72.5 & 50.3 & 79.0 & 77.9 \\
Phishing & 95.4 & \textbf{95.5} & 71.9 & 83.7 & 64.6 & 94.4 & 83.8 & \textbf{96.6} & 96.0 & 76.8 & 88.9 & 73.0 & 95.2 & 85.7 \\
Electricity & \textbf{92.5} & 78.6 & 63.0 & 77.9 & 65.5 & 76.4 & 75.9 & \textbf{93.8} & 81.0 & 65.7 & 79.5 & 66.4 & 80.0 & 77.1 \\
LUData & 70.6 & 72.6 & 56.1 & 67.9 & 58.1 & 76.3 & \textbf{83.6} & 76.5 & 80.7 & 55.1 & 81.0 & 60.2 & 83.8 & \textbf{85.2} \\
\midrule
Average & \textbf{67.7} & 66.2 & 60.7 & 59.9 & 56.7 & 63.3 & 66.7 & \textbf{69.4} & 68.7 & 61.1 & 62.9 & 53.9 & 65.5 & 65.9 \\
\bottomrule
\end{tabular}
\endgroup
\end{table*}

\subsection{Evaluation and Statistical Analysis}

All predictions are evaluated prequentially before the current query and
model update. Macro-F1 and AUC are the primary effectiveness metrics.
Macro-F1 averages the per-class F1 scores with equal weight, so the minority
class contributes as much as the majority class, and AUC measures
threshold-free ranking quality from the recorded probability of mapped
class~1. We use both because overall accuracy can remain high under imbalance
while minority recognition deteriorates. Minority-F1 is used only as a
class-specific ablation diagnostic: its evaluation class is fixed once from
the complete stream after a run and never guides online querying. Complete
labels are used after streaming only to score the already recorded
predictions. Runtime is treated separately as an implementation cost.

Statistical tests are conducted separately for each metric and annotation
budget. Results are first averaged over five seeds within each method,
stream, and budget, except for DBAL's single effective run. The resulting 14
unrounded stream-level values form the paired observations. ReHedge is
compared with each of six baselines using two-sided Wilcoxon signed-rank
tests; zero paired differences receive the implementation's standard
Wilcoxon treatment. Holm correction is applied across the six comparisons
within each metric and budget. A Friedman test with stream as the blocking
factor is applied to the same values across all seven systems. Mean ranks are
descriptive, and statistical conclusions use adjusted $p<0.05$.

Each stochastic run uses one seed from $\{0,1,2,3,4\}$, which initializes the
Python, NumPy, and PyTorch (CPU and CUDA) random number generators before the
stream starts (with step-indexed \texttt{SeedSequence} streams for candidate
draws and SMOTE interpolation in ReHedge); BOS receives the corresponding
positive seed $s+1\in\{1,2,3,4,5\}$ through a protocol-only MOA wrapper
(\texttt{SeededALRandom}, option \texttt{-x}) that exposes
\texttt{ALRandom}'s inherited \texttt{setRandomSeed} method without altering
its query or training logic.

\section{Results under Restrictive Budgets}
\label{app:lowbudget}
\label{app:low_budget}
\label{app:low-budget-results}

Tables~\ref{tab:low_f1} and~\ref{tab:low_auc} report the full per-stream
results at annotation budgets of 3\% and 5\%. These settings complement the
10\% and 20\% results in the main text and show how the methods behave when
supervision is close to the charged initialization cost.

At 3\%, ReHedge obtains the highest mean AUC (67.7) and leads on six streams
for this metric. Its mean Macro-F1 is 59.9, 0.04 points above DSAAI before
rounding, and it leads on four streams. The Friedman test does not reject
equal Macro-F1 performance across the seven systems ($p=0.174$). At 5\%,
ReHedge has the highest mean Macro-F1 (62.5) and AUC (69.4). Its mean AUC
margin over OALE is 0.65 points before rounding, while several baselines lead
on individual streams. The heterogeneous outcomes indicate that differences
among the complete systems are less pronounced under the two most restrictive
budgets.

\section{Complete Ablation Analyses}
\label{app:complete_ablations}

The following tables provide the absolute results underlying the compact
ablation summary in the main text. Within each stream, results are first
averaged over five seeds. Reported standard deviations are then computed
across the 14 stream-level means and therefore describe cross-stream
heterogeneity rather than uncertainty across seeds.

\subsection{Acquisition Ablation}

The acquisition ablation fixes the full ReHedge learner and token
settlement. The component variants remove candidate-level
inverse-propensity weighting, the class-balanced utility, or prior-safe
exploration. The two replacement policies use random or conventional
uncertainty sampling while retaining the same settlement mechanism.
Every run purchases either $K$ or $K-1$ labels. This design isolates
acquisition effects from changes in model capacity, replay construction,
and realized annotation cost.

Composition error is an offline diagnostic of the cumulative discrepancy
between the class composition tracked by the acquisition policy and the
corresponding full-stream cumulative composition. It is unavailable to the
learner during prediction or querying and therefore evaluates tracking
fidelity without feeding population statistics back into online decisions.
Table~\ref{tab:acquisition_ablation} shows that the full acquisition rule
achieves the highest aggregate AUC (0.7503). Removing prior-safe exploration
produces the largest Macro-F1 reduction among the component ablations, from
0.6526 to 0.6446 ($-0.0081$), lowers AUC to 0.7429 ($-0.0074$), and increases
composition error by 68\%, from 0.0234 to 0.0392. Removing IPW or the
class-balanced utility shifts Macro-F1 and Minority-F1 by at most 0.0010
while reducing AUC by 0.0028 and 0.0021, respectively. Under the same token
gate, random and conventional uncertainty sampling reduce aggregate AUC by
0.0070 (to 0.7433) and 0.0090 (to 0.7413). Random sampling attains the lowest
composition error (0.0175) by querying uniformly, whereas uncertainty
sampling attains slightly higher Macro-F1 (0.6637) and Minority-F1 (0.4484)
when paired with the full learner but degrades AUC to 0.7413 and composition
error to 0.0385.

\begin{table*}[t]
\centering
\caption{Acquisition ablation at the 10\% target budget, with the full ReHedge
learner and token settlement fixed. Metrics are reported on a 0--1 scale.
Entries are the mean $\pm$ sample standard deviation across the 14 stream-level
means; the standard deviation reflects cross-stream heterogeneity, not
uncertainty across random seeds. Higher is better for the effectiveness metrics;
lower is better for composition error. Bold indicates the best aggregate mean
and does not denote statistical significance.}
\label{tab:acquisition_ablation}
\small
\setlength{\tabcolsep}{5pt}
\begin{tabular}{lcccc}
\toprule
Acquisition policy & Macro-F1 $\uparrow$ & AUC $\uparrow$ &
Minority-F1 $\uparrow$ & Composition error $\downarrow$ \\
\midrule
Full ReHedge acquisition & 0.6526 $\pm$ 0.1480 &
\textbf{0.7503} $\pm$ 0.1343 & 0.4471 $\pm$ 0.2835 &
0.0234 $\pm$ 0.0149 \\
Without IPW & 0.6518 $\pm$ 0.1481 & 0.7475 $\pm$ 0.1349 &
0.4463 $\pm$ 0.2834 & 0.0206 $\pm$ 0.0125 \\
Without class-balanced utility & 0.6537 $\pm$ 0.1483 &
0.7482 $\pm$ 0.1368 & 0.4462 $\pm$ 0.2845 & 0.0217 $\pm$ 0.0143 \\
Without prior-safe exploration & 0.6446 $\pm$ 0.1547 &
0.7429 $\pm$ 0.1408 & 0.4444 $\pm$ 0.2877 & 0.0392 $\pm$ 0.0237 \\
Random + tokens & 0.6515 $\pm$ 0.1464 & 0.7433 $\pm$ 0.1387 &
0.4417 $\pm$ 0.2837 & \textbf{0.0175} $\pm$ 0.0059 \\
Uncertainty + tokens & \textbf{0.6637} $\pm$ 0.1418 & 0.7413 $\pm$ 0.1400 &
\textbf{0.4484} $\pm$ 0.2842 & 0.0385 $\pm$ 0.0262 \\
\bottomrule
\end{tabular}
\end{table*}

\begin{figure*}[t]
\centering
\includegraphics[width=0.82\textwidth]{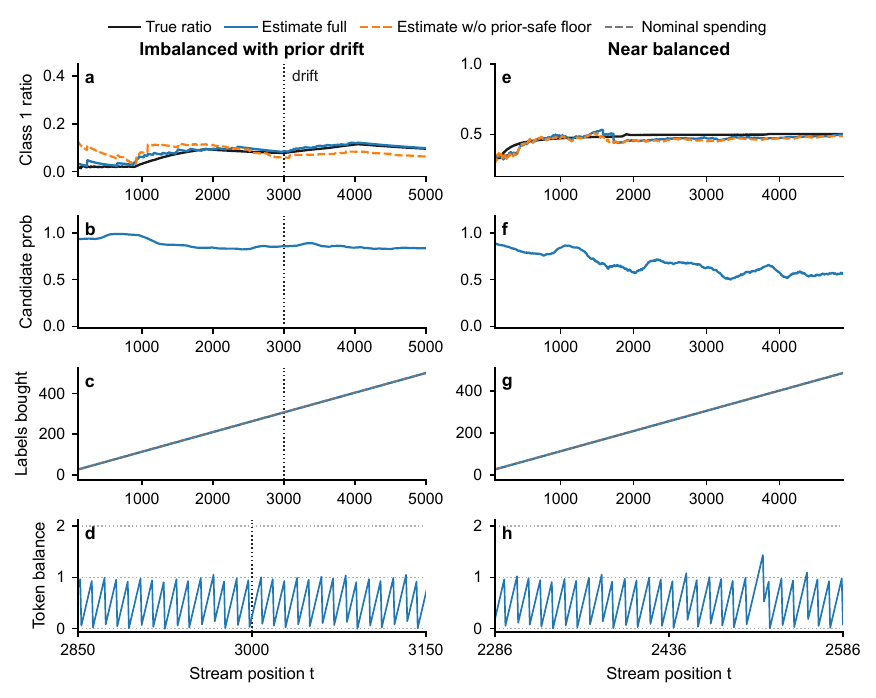}
\caption{Acquisition diagnostics on an imbalanced prior-drift stream and a
near-balanced stream at the 10\% budget (seed 0). Class-1 composition is
compared for full ReHedge and the variant without prior-safe exploration;
the remaining rows show the full candidate probability, cumulative purchases
against nominal spending, and token balance near the stream midpoint.}
\label{fig:acquisition_diagnostics}
\end{figure*}

Figure~\ref{fig:acquisition_diagnostics} illustrates these trajectories on an
imbalanced prior-drift stream and a near-balanced stream at the 10\% budget
(seed 0); these trajectories are descriptive diagnostics rather than
additional replicated significance tests. After the drift point ($t>3000$) on
the imbalanced stream, the mean absolute class-1 tracking error is 0.0066 for
full ReHedge and 0.0274 without the prior-safe floor, reducing Macro-F1 from
0.6522 to 0.6062 when the floor is removed. On the near-balanced stream
($t>100$), where $\delta_t$ stays small, the corresponding tracking errors
are 0.0243 for full ReHedge and 0.0283 without the floor (compared with
0.0097 for unit-count tracking without IPW, reflecting mild variance from
inverse-propensity weighting near class balance). The full runs purchase 500
of 500 and 487 of 487 target labels, respectively, and all logged token
balances remain strictly in $[0,2)$. The figure therefore supports the
intended protection under imbalanced prior drift while illustrating its
near-balanced behavior.

\subsection{Learner Ablation}
The learner ablation fixes the ReHedge acquisition policy and replays
the same purchased-label sequence for every learner configuration.
The single-head multilayer perceptron provides the plain online
reference, whereas Multi-depth Hedge combines predictions across
network depths. Two partial variants add either balanced replay or the
minority penalty, and the full ReHedge learner includes both. Replay
modifies the gradient update, while the penalty modifies the mixture
weights when individual heads miss minority anchors. The fixed-uniform
control retains the same 20-head architecture, balanced replay, and
purchased labels as the full learner but replaces adaptive Hedge
weights with $\alpha_j=1/20$. Because this protocol replays the exact
purchase sequence recorded from full ReHedge under deterministic
execution, the full-learner row reproduces the effectiveness metrics of
the end-to-end full system in Table~\ref{tab:acquisition_ablation}.

\begin{table*}[t]
\centering
\caption{Learner ablation at the 10\% target budget, with ReHedge acquisition
and a fixed shared purchased-label sequence. Effectiveness metrics use a
0--1 scale. Performance entries are the mean $\pm$ sample standard deviation
across the 14 stream-level means; the standard deviation reflects
cross-stream heterogeneity, not uncertainty across random seeds. Derived
aggregate differences reported in the text and in the main paper are
computed from unrounded values and may differ in the last digit from
differences of the rounded entries. Mean rank is averaged across Macro-F1
and AUC ranks; lower is better. Runtime is the mean wall-clock time in
seconds under the common timing protocol.}
\label{tab:learner_ablation}
\small
\setlength{\tabcolsep}{5pt}
\begin{tabular}{lccccc}
\toprule
Learner & Macro-F1 $\uparrow$ & AUC $\uparrow$ & Minority-F1 $\uparrow$ &
Mean rank $\downarrow$ & Runtime (s) $\downarrow$ \\
\midrule
Single-head MLP & 0.5171 $\pm$ 0.1094 & 0.5995 $\pm$ 0.1271 &
0.1744 $\pm$ 0.2849 & 5.71 & \textbf{24.0} \\
Multi-depth Hedge & 0.5882 $\pm$ 0.1737 & 0.7089 $\pm$ 0.1549 &
0.2614 $\pm$ 0.3814 & 4.38 & 32.2 \\
Hedge + replay & \textbf{0.6531} $\pm$ 0.1439 & 0.7476 $\pm$ 0.1334 &
0.4460 $\pm$ 0.2801 & 2.61 & 33.3 \\
Hedge + penalty & 0.5904 $\pm$ 0.1720 & 0.7096 $\pm$ 0.1535 &
0.2734 $\pm$ 0.3865 & 3.88 & 32.2 \\
Fixed-uniform heads & 0.6522 $\pm$ 0.1440 & 0.7473 $\pm$ 0.1334 &
0.4443 $\pm$ 0.2804 & 2.46 & 32.3 \\
Full ReHedge learner & 0.6526 $\pm$ 0.1480 &
\textbf{0.7503} $\pm$ 0.1343 & \textbf{0.4471} $\pm$ 0.2835 &
\textbf{1.96} & 47.9 \\
\bottomrule
\end{tabular}
\end{table*}

Relative to the single-head MLP, the full learner improves Macro-F1,
AUC, and Minority-F1 by 0.1356, 0.1508, and 0.2727, respectively
(Table~\ref{tab:learner_ablation}). Multi-depth Hedge accounts for gains
of 0.0712 Macro-F1, 0.1093 AUC, and 0.0871 Minority-F1. Adding balanced
replay to Hedge provides further gains of 0.0648 Macro-F1, 0.0388 AUC,
and 0.1846 Minority-F1, whereas adding only the minority penalty has
smaller effects on the primary metrics ($+0.0021$ and $+0.0008$) while
increasing Minority-F1 from 0.2614 to 0.2734. Removing only the penalty
from the full learner shifts Macro-F1 by $-0.0004$ and lowers AUC and
Minority-F1 by 0.0027 and 0.0011, respectively.

The fixed-uniform control further isolates adaptive head weighting
from the multi-depth architecture. The full learner achieves higher
stream-level means on 10/14 streams for Macro-F1, 7/14 for AUC, and
10/14 for Minority-F1, with aggregate mean differences of $+0.05$,
$+0.30$, and $+0.28$ percentage points. None of these differences is
significant after Holm correction (adjusted $p=0.7148$, $0.5352$, and
$0.5178$, respectively). Across all six configurations, the full learner
obtains the best mean rank of 1.96, followed by fixed-uniform
aggregation at 2.46 and Hedge with replay at 2.61. End-to-end execution
of the full system averages 47.9 seconds per stream, whereas replay-only
evaluations average 33.3 seconds for Hedge with replay, 32.3 seconds for
fixed-uniform aggregation, and 24.0 seconds for the single-head
reference. Overall, the results attribute most of the learner
improvement to multi-depth aggregation and class-balanced replay, with
adaptive weighting providing a smaller ranking advantage.

\subsection{Joint Acquisition and Learner Ablation}
\label{app:joint_ablation}

The joint experiment crosses the full ReHedge acquisition rule and
conventional uncertainty sampling with the full ReHedge learner and a
single-head MLP. All four configurations are rerun end to end, allowing
the acquisition policy to interact with the predictions produced by its
paired learner. This factorial design isolates acquisition and learner
effects while retaining the prediction feedback arising during
sequential querying and model updates.

Table~\ref{tab:joint_ablation} confirms that the adaptation module
dominates overall gains. Replacing the single-head MLP with the full
ReHedge learner improves Macro-F1 by 0.1573 under uncertainty sampling
and 0.1461 under ReHedge acquisition, and improves AUC by 0.1565 and
0.1616, respectively. Switching from uncertainty sampling to ReHedge
acquisition consistently improves AUC under both learners ($+0.0038$
with the single-head MLP and $+0.0090$ with the full learner), with a
small interaction effect ($-0.0113$ in Macro-F1 and $+0.0051$ in AUC).

\begin{table*}[t]
\centering
\caption{Joint acquisition and learner ablation at the 10\% target
budget. Results are first averaged over five seeds within each stream;
entries are the mean $\pm$ sample standard deviation across the 14
stream-level means. Metrics use a 0--1 scale. Bold indicates the best
aggregate mean.}
\label{tab:joint_ablation}
\small
\setlength{\tabcolsep}{7pt}
\begin{tabular}{@{}llcc@{}}
\toprule
Acquisition & Learner & Macro-F1 $\uparrow$ & AUC $\uparrow$ \\
\midrule
Uncertainty + tokens & Single-head MLP
& 0.5064 $\pm$ 0.0938 & 0.5849 $\pm$ 0.1073 \\
ReHedge acquisition & Single-head MLP
& 0.5066 $\pm$ 0.1123 & 0.5887 $\pm$ 0.1264 \\
Uncertainty + tokens & Full ReHedge learner
& \textbf{0.6637} $\pm$ 0.1418 & 0.7413 $\pm$ 0.1400 \\
ReHedge acquisition & Full ReHedge learner
& 0.6526 $\pm$ 0.1480 & \textbf{0.7503} $\pm$ 0.1343 \\
\bottomrule
\end{tabular}
\end{table*}

\section{Efficiency and Reproducibility}
\label{app:efficiency_reproducibility}

\subsection{Runtime Protocol and Results}

Wall-clock runtime measures the complete temporal pass through a stream,
including prediction, query generation, token settlement, and all
purchased-label model updates. Offline aggregation, statistical testing,
and table or figure generation are excluded. The runs use a charged
initialization of 20 labels, include initialization in the target budget,
record metrics every 100 items, and disable per-item prediction logging
and auxiliary batch-timing instrumentation.

All experiments, including the main benchmark, matched-cost reruns,
ablations, and runtime benchmark, were run on a workstation equipped with an
Intel Core i9-13900K CPU (32 logical threads), 64\,GB of RAM, and an NVIDIA
GeForce RTX 4090 GPU (24\,GB VRAM), running 64-bit Windows~11 (build
10.0.26300) with CUDA~11.8 installed. For deterministic cross-platform
reproducibility, all reported ReHedge runs (including the runtime benchmark)
were executed on CPU with single-thread BLAS and PyTorch execution per
stream--seed worker, while the external baselines ran on their native Python
or Java CPU execution backends. Because the compared systems span PyTorch,
native Python, and MOA Java implementations, wall-clock results characterize
the concrete implementations rather than normalized algorithmic complexity.

At the 10\% and 20\% annotation budgets, ReHedge required mean
wall-clock times of 47.9 and 77.4 seconds per stream, respectively
(31.2 and 35.4 seconds at the 3\% and 5\% budgets). The corresponding
means of the baseline implementations ranged from 1.1 to 17.5 seconds at
10\% and from 1.1 to 17.9 seconds at 20\%. The additional cost is
consistent with ReHedge evaluating $J=20$ depthwise heads and performing
one forward and backward update on a class-balanced replay batch of at
most $2m$ items after every purchased label. The present implementation
therefore trades computation for predictive performance.

\subsection{Environment and Baseline Sources}

The core ReHedge environment uses Python~3.10.9, NumPy~1.23.5,
pandas~1.5.3, scikit-learn~1.2.1, SciPy~1.10.0, PyTorch~2.1.2 (CUDA~11.8
build \texttt{2.1.2+cu118}), and matplotlib~3.7.0. Synthetic source streams
were generated with River~0.21 (\texttt{river>=0.21,<0.24}). Awesome-OL
baselines additionally use \texttt{scikit-multiflow}~0.5.3, and BOS and DBAL
run on OpenJDK~17.0.14 with MOA~2021.07.0.

Our ReHedge source code, strict-protocol baseline adapters, statistical-test
and table-generation scripts, and benchmark datasets are publicly released
under the MIT License at \url{https://github.com/duhope/ReHedge}. The
official external baseline implementations are archived from DBAL
(\url{https://github.com/gabrieljaguiar/DBAL}, commit \texttt{1066823},
GPL-3.0) and BOS
(\url{https://github.com/canoalberto/budgetbasedoversampling}, commit
\texttt{8e9a3d0}, GPL-3.0). The Awesome-OL source subset is obtained from
\url{https://github.com/liuzy0708/Awesome-OL} (GPL-3.0; SHA-256 prefixes:
\texttt{clf\_BLS.py} \texttt{c74a120}, \texttt{clf\_OALE.py} \texttt{4bc3068},
\texttt{str\_CogDQS.py} \texttt{1203f69}, \texttt{str\_MTSGQS.py}
\texttt{cff5cab}, and \texttt{str\_DSA\_AI.py} \texttt{3466f9c}).

The released DBAL implementation fixes its internal random seed to 42.
Repeated invocations therefore produce the same trajectory, and DBAL is
treated as one effective run rather than as multiple independent replicates.
The public repository records this exception explicitly in the run manifests,
statistical scripts, and summary tables.

\end{document}